\documentclass[10pt,twocolumn,letterpaper]{article}

\usepackage[pagenumbers]{cvpr}

\usepackage{microtype}

\renewcommand{\paragraph}[1]{\vspace{.5em}\noindent\textbf{#1.}}
\usepackage{placeins}
\usepackage{colortbl}

\usepackage{xcolor}
\usepackage{pifont}

\newcommand{\oursthreeD}{\textsc{Ours}}
\newcommand{\oursrot}{\textsc{Ours-Rot}}
\newcommand{\GA}{GA}
\newcommand{\llatlas}{LL-Atlas\xspace}
\newcommand{\gvset}{GV-81K\xspace}
\newcommand{\objset}{Obj-6K\xspace}
\newcommand{\R}{\mathbb{R}}
\newcommand{\logm}{\operatorname{logm}}
\newcommand{\expm}{\operatorname{expm}}
\newcommand{\roll}{\operatorname{roll}}

\definecolor{cvprblue}{rgb}{0.21,0.49,0.74}
\usepackage[pagebackref,breaklinks,colorlinks,allcolors=cvprblue]{hyperref}
\AtEndPreamble{\newtheorem{proposition}{Proposition}\crefname{proposition}{Proposition}{Propositions}}

\title{A Video Diffusion Transformer as a Better Gaussian Atlas Generator Without Rendering Losses}

\author{Shengting Cao\\
Knox College\\
{\tt\small scao@knox.edu}
}

\begin{document}
\maketitle
\begin{abstract}
Given limited 3D data, a practical route to 3D generation is Gaussian Atlas, which stores 3D Gaussians on a 2D grid so
that a pretrained 2D diffusion UNet can be fine-tuned to generate them. Many of the strongest generators nowadays are video diffusion transformers. In this work, we design a
framework that repurposes the video diffusion transformer Wan2.1~\cite{wan2025wan} for 3D generation with its original flow-matching objective alone and a specially designed
latitude--longitude atlas (\llatlas). \llatlas{} changes Gaussian Atlas in two places: it maps the 3D Gaussians onto a latitude--longitude grid
with only a one-step optimal transport, and it stores each covariance as its matrix logarithm instead of a scale and a quaternion. Because its rows and
columns are latitude and longitude, a rotation about the vertical axis is exactly a shift of its columns. This
makes the atlas interpretable. For example, the model's attention can be read directly on the atlas. In
our controlled experiments with identical data and compute, our model surpasses our re-implementation of Gaussian Atlas. It reaches the final FID of Gaussian Atlas with 7.5$\times$ fewer training samples and 8$\times$ fewer GPU-hours.
In the ablation study, we find that the atlas alone is enough supervision, as the rendering losses of Gaussian
Atlas do not improve the image quality of either generator, that the generator contributes the largest quality gain,
and that the pretrained video weights speed up early training and improve text alignment.
\end{abstract}

\section{Introduction}
\label{sec:intro}

\begin{figure*}[t]\centering
\includegraphics[width=\textwidth]{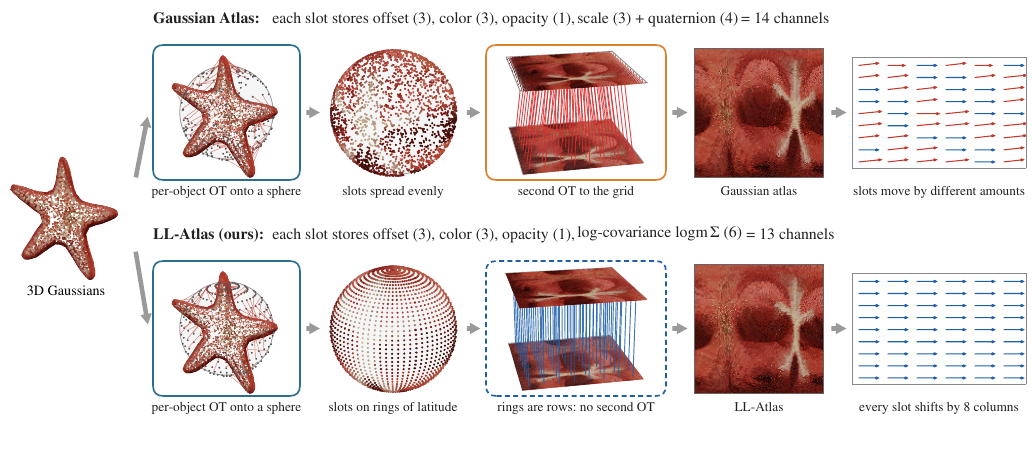}
\caption{\textbf{\GA{} vs.\ \llatlas{}} on one GaussianVerse test object. Top: \GA's evenly spread slots and its
second transport to the grid (middle; one line per $16{\times}16$ cells). Bottom: \llatlas{} (latitude--longitude atlas), whose slots lie on rings of
latitude, the rows of the grid. Right: where each atlas pixel moves when the object rotates by 22.5$^\circ$. Details in \cref{sec:atlas}.}
\label{fig:atlas_compare}
\end{figure*}

3D content is central to games, film, AR/VR and simulation for robotics, and creating it by hand is slow and requires
expertise. 3D Gaussian Splatting~\cite{kerbl2023gaussiansplatting} has become a common representation of 3D objects:
an object is a set of 3D Gaussians, fitted to its multi-view images, that renders in real time. Learning algorithms can be designed to predict or generate it directly~\cite{tang2024lgm,zhang2024gaussiancube}.
We focus on generating 3D objects in this representation from text.

3D generation, with Gaussians among its main representations, has progressed quickly. Native 3D generators trained on structured 3D
representations~\cite{zhang2024gaussiancube,xiang2025trellis} and large feed-forward models that turn generated
multi-view images~\cite{shi2024mvdream} into 3D~\cite{li2024instant3d,tang2024lgm} now produce high-quality objects. However, their quality
 is dependent on large 3D training sets~\cite{deitke2023objaverse}, and high-quality 3D assets are orders of magnitude
scarcer than images and videos. A practical route with limited 3D data is therefore to repurpose a generator pretrained
on 2D data.

Gaussian Atlas (\GA)~\cite{xiang2025gaussianatlas} follows this route. It transports the Gaussians of an object onto
points spread evenly over a sphere and places these points on a square grid, the \emph{atlas}, by a second transport.
A pretrained image diffusion UNet~\cite{rombach2022ldm} fine-tuned on such atlases outperforms the same network trained from scratch. \GA{} still has three limitations. First, its generator is an image
UNet, whereas many of the strongest open generators are now diffusion transformers~\cite{peebles2023dit} trained with
flow matching~\cite{lipman2023flowmatching} on large collections of images and videos~\cite{wan2025wan}. Second, its atlas has two problems: 1) it does not encode the sphere, so a rotation moves its Gaussians in the atlas by different amounts (\cref{fig:atlas_compare}), and 2) its covariances are stored as a scale and a quaternion, which is not
unique. Third, its training is slow: every training step also renders the predicted Gaussians for the
rendering loss. 

In this paper, we ask whether a video diffusion transformer can be a better Gaussian atlas generator, and address the three limitations. \textbf{First}, we replace the UNet by Wan2.1~\cite{wan2025wan}, a pretrained video diffusion transformer, and change it as little as possible: the atlas takes the place of its VAE latent (\cref{fig:pipeline}). \textbf{Second}, we introduce the latitude--longitude atlas (\llatlas), which changes \GA's atlas in two places: its transport targets lie on a
latitude--longitude grid (rows: elevation; columns: azimuth), so the second transport is not needed and, as in an equirectangular panorama~\cite{lu2026gimbal360,park2026spherediff}, rotating any object about its vertical axis is
\emph{exactly} a horizontal shift of its atlas (\cref{prop:equiv}); and each covariance is stored as its matrix logarithm, which is unique for each Gaussian. \textbf{Third}, we train the model with its own flow-matching objective alone, so that no step needs rendering: the flow-matching loss already supervises every parameter of every Gaussian.

In summary, our contributions are as follows. (\emph{i})~We show that a pretrained video diffusion transformer is a better
Gaussian atlas generator than \GA's image UNet under identical data and compute: on GaussianVerse, it reaches the final
FID of \GA{} with 7.5$\times$ fewer training samples. (\emph{ii})~We introduce LL-Atlas, on which a rotation is an exact
column shift and the model's attention can be read on the object, at no cost in quality. (\emph{iii})~Through ablations,
we show that the generator gives the largest gain, that \GA's rendering losses (L1 on color and on mask, and LPIPS~\cite{zhang2018lpips}) do not improve image quality, and that
the pretrained video weights mainly speed up early training and improve text alignment.

\section{Related Work}
\label{sec:related}

\paragraph{Gaussian Splatting} 3D Gaussian Splatting~\cite{kerbl2023gaussiansplatting} represents a scene or an object
as a set of 3D Gaussians, each with a position, a covariance, a color and an opacity, which is fitted to multi-view
images and rendered in real time by rasterization. 3D generators optimize Gaussians against a 2D diffusion
prior~\cite{tang2024dreamgaussian}, reconstruct 3D from generated multi-view images~\cite{shi2024mvdream} with large
feed-forward models~\cite{li2024instant3d,tang2024lgm,zou2024triplane}, or are trained natively on structured 3D
representations, such as a voxel grid of Gaussians~\cite{zhang2024gaussiancube} or sparse structured
latents~\cite{xiang2025trellis}. These generators rely on large 3D training sets, which are far scarcer than image
and video data.

\paragraph{2D representations of 3D} To reuse pretrained image generators, a line of work gives 3D content an
image-like structure. Geometry images~\cite{elizarov2025geometryimage,yan2024omages} store a surface over a UV
parameterization, so they require meshes with UV charts, and object images use $64{\times}64$ pixels~\cite{yan2024omages}; spherical projection maps~\cite{zhang2025spgen} encode geometry only. For
Gaussians, splatter images assign Gaussians to the pixels of a few fixed views and are generated by a pretrained image
diffusion model, directly~\cite{meng2025zero1g} or as VAE latents~\cite{lin2025diffsplat}; consistency across views
then has to be enforced with cross-view attention~\cite{meng2025zero1g} or a rendering loss~\cite{lin2025diffsplat}.
UVGS~\cite{rai2025uvgs} maps Gaussians to a spherical UV grid but needs an additional network to compress their
attributes into three channels. Atlas Gaussians~\cite{yang2025atlasgaussians} represents a shape as local patches that
decode to Gaussians, but trains its own autoencoder and latent diffusion model instead of reusing an image generator. Gaussian
Atlas~\cite{xiang2025gaussianatlas} transports the Gaussians of an object onto a sphere and then onto a square grid,
and fine-tunes Stable Diffusion~\cite{rombach2022ldm} on these atlases with rendering losses; after the
second transport, the rows and columns of its grid are not latitude and longitude. In an equirectangular panorama they
are, and a rotation about the vertical axis is a circular shift of the image, a property used in panoramic image
generation~\cite{lu2026gimbal360,park2026spherediff}.

\paragraph{Video models for 3D generation} SV3D~\cite{voleti2024sv3d}, V3D~\cite{chen2025v3d} and
GSV3D~\cite{tao2025gsv3d} use video diffusion models to generate orbital views of an object and recover 3D from them.
For scenes, Wonderland~\cite{liang2025wonderland}, Lyra~\cite{bahmani2026lyra} and, for dynamic scenes,
Diff4Splat~\cite{pan2026diff4splat} decode 3D Gaussians from the latents of a video model, VideoRFSplat~\cite{go2025videorfsplat} fine-tunes a video model to generate multi-view images
jointly with camera poses, and Generative Gaussian Splatting~\cite{schwarz2025generativegs} adds a feature field of 3D
Gaussians to a latent video diffusion model, which is decoded into views or upsampled into a radiance field. In all of
them, the video model operates on views or their latents, and the 3D output comes from a reconstruction step or a
dedicated 3D module.

\section{Method}
\label{sec:method}

\begin{figure*}[t]\centering
\includegraphics[width=\textwidth]{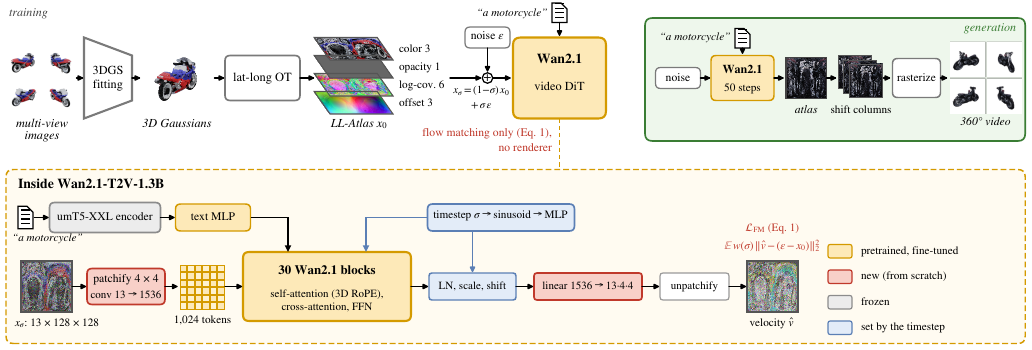}
\caption{\textbf{Overview.} Top: training (an object's 3D Gaussians become an \llatlas; Wan2.1 learns to denoise it
with flow matching only) and generation (a generated atlas, shifted column by column, gives a $360^\circ$ rotation video). Bottom:
inside Wan2.1-T2V-1.3B (colors: see the legend). Details in \cref{sec:wanatlas}.}
\label{fig:pipeline}
\end{figure*}

This section describes how we turn a pretrained video diffusion transformer into a generator of 3D Gaussians
(\cref{fig:pipeline}). After the preliminaries (\cref{sec:prelim}), we construct \llatlas{}, whose rows and columns are
latitude and longitude (\cref{sec:atlas}), adapt Wan2.1 to generate it (\cref{sec:wanatlas}), and turn a generated
atlas into an exact rotation video (\cref{sec:rotvideo}).

\subsection{Preliminaries}
\label{sec:prelim}
\paragraph{3D Gaussians} An object is a set $\mathcal G=\{g_k\}_{k=1}^{N}$ of $N$ anisotropic Gaussians
$g_k=(\mu_k,\Sigma_k,\alpha_k,c_k)$ with center $\mu_k\in\R^3$, covariance $\Sigma_k$, opacity $\alpha_k\in(0,1)$ and
view-independent color $c_k\in(0,1)^3$, rendered by differentiable splatting. Usually $\Sigma=R_q\,\mathrm{diag}(\ell)^2R_q^\top$
is stored as a scale $\ell\in\R^3_{>0}$ and a unit quaternion $q$ (rotation $R_q$).

\paragraph{Flow matching~\cite{lipman2023flowmatching,liu2023rectifiedflow}} A flow-matching model generates data by
moving a sample of pure noise towards the data step by step. During training, a data sample is mixed with noise at a
random level, a point on the straight line between the two, and the network learns the direction of this line, \ie,
which way to move to remove the noise. Formally, given data $x_0$, noise $\epsilon\sim\mathcal N(0,I)$ and $\sigma\in[0,1]$,
$x_\sigma=(1-\sigma)x_0+\sigma\epsilon$, and a network $v_\psi$ is trained to predict the velocity $\epsilon-x_0$:
\begin{equation}
\mathcal L_{\mathrm{FM}}(x_0)=\mathbb E_{\sigma,\epsilon}\, w(\sigma)\,\big\|v_\psi(x_\sigma,\sigma,y)-(\epsilon-x_0)\big\|_2^2 ,
\label{eq:fm}
\end{equation}
with text condition $y$, noise levels $\sigma$ shifted towards high noise (shift 5) and a bell-shaped weighting $w$ that
emphasizes intermediate noise levels. Wan2.1 is pretrained with flow matching~\cite{wan2025wan}, and we fine-tune it
with $\mathcal L_{\mathrm{FM}}$. Sampling integrates the
learned ODE from $\sigma{=}1$ to $0$ (UniPC~\cite{zhao2023unipc}, 50 steps) with classifier-free
guidance~\cite{ho2022classifierfree}.

\subsection{The latitude--longitude Gaussian atlas}
\label{sec:atlas}
An atlas arranges the $N$ Gaussians of an object on an $H{\times}W$ grid so that an image generator can process them.
We want its rows and columns to be latitudes and longitudes, so that a rotation is a column shift and a map over
the atlas can be read on the object.
We introduce \llatlas{} following the bottom row of \cref{fig:atlas_compare} from left to right. The top row shows how
\GA{} builds its atlas, and the last column shows what happens to both atlases when the object rotates.
 
Both atlases start by assigning the 3D Gaussians of an object to
slots on a sphere around it. An object has $N{=}H{\times}W$ Gaussians ($128{\times}128$, \ie, 16{,}384) and is in its
canonical orientation. We center it at $o$, the midpoint of the bounding box of its visible Gaussians, and place $N$
slots $s_n$ on a sphere of radius $r$ around $o$. Each Gaussian then goes to exactly one slot, chosen by optimal
transport:
\begin{equation}
\gamma^\star=\arg\min_{\gamma\in S_N}\ \sum_{k=1}^{N}\big\|\mu_k-o-s_{\gamma(k)}\big\|_2^2 .
\label{eq:ot}
\end{equation}
Here $S_N$ is the set of one-to-one assignments of the $N$ Gaussians to the $N$ slots, and $s_{\gamma(k)}$ is the slot
that assignment $\gamma$ gives to Gaussian $g_k$. The best assignment $\gamma^\star$ moves the Gaussians onto the sphere
with the least total squared distance. Only the centers $\mu_k$ enter the cost, and the other parameters of a Gaussian
move with it. We index a slot by $n$ on the sphere and by its grid cell $(i,j)$ in the atlas. The radius $r$ is the
same for all objects and close to their size (\cref{sec:setup}). We solve \cref{eq:ot} \emph{exactly} using Bertsekas' auction algorithm with a decreasing bid increment~\cite{bertsekas1988auction}.
Its total cost matches that of an exact linear-assignment solver on real objects, and since it needs no $N{\times}N$
cost matrix, it takes seconds per object instead of 17--38 minutes.

As the second column of \cref{fig:atlas_compare} shows, the two atlases differ in the slots $s_n$. \llatlas{} places
them on rings of latitude, $W$ per ring:
\begin{equation}
\begin{aligned}
s_{ij}&=r\,(\sin\theta_i\cos\phi_j,\ \sin\theta_i\sin\phi_j,\ \cos\theta_i),\\
\theta_i&=\pi(i+\tfrac12)/H,\qquad \phi_j=2\pi j/W .
\end{aligned}
\label{eq:grid}
\end{equation}
In the third column, the upper plane unwraps the sphere, the lower plane is the atlas, and each slot is linked to its
cell. For \llatlas{}, ring $i$ is row $i$ and slot $j$ of a ring is column $j$, so every slot drops straight down onto
its cell and no second transport is needed. Rows are latitudes and columns are longitudes, so a map over the atlas, such
as an attention map, can be read directly on the object (\cref{sec:exp_repr}). The price is that slots are denser near
the poles, up to $1/\sin(\pi/(2H))\approx81$ times at the outermost rows, since every ring holds $W$ slots. \GA{} instead
spreads its slots evenly over the sphere. These slots have no rows or columns, so \GA{} assigns them to the grid cells
by a second transport, computed once for all objects. We call this the \emph{two-step layout}. Its rows are bands of
equal area rather than latitudes.

The fourth column in \cref{fig:atlas_compare} shows each slot stores the Gaussian assigned to it. Both atlases store its
offset $\delta$ from the slot, its color and its opacity. \GA{}
uses a scale $\ell$ and a quaternion $q$, \llatlas{} the matrix logarithm $\Lambda$ of $\Sigma$~\cite{arsigny2006logeuclidean}:
\begin{equation}
\begin{aligned}
\text{\GA:}\quad&\Sigma=R_q\,\mathrm{diag}(\ell)^2R_q^\top=R_{-q}\,\mathrm{diag}(\ell)^2R_{-q}^\top,\\
\text{\llatlas:}\quad&\Lambda=\logm\Sigma,\qquad \Sigma=\expm(\Lambda).
\end{aligned}
\label{eq:cov}
\end{equation}
The same $\Sigma$ has several $(\ell,q)$, so \GA's training targets contain arbitrary choices while $\Lambda$ is unique, always
decodes to a valid covariance, and rotates with the Gaussian. A slot thus has 13 channels (offset 3, log-covariance 6, opacity 1, color 3; \GA: 14),
standardized with training-set statistics, and the atlas $A$ is the grid of slots. Encoding followed by decoding is
lossless.

The last column of \cref{fig:atlas_compare} shows where each atlas pixel goes when the object rotates by
22.5$^\circ$, \ie, 8 of 128 columns: every pixel of \llatlas{} moves by exactly 8 columns (blue), but most pixels of
the \emph{two-step layout} do not (red). Formally, let $R_z$ rotate the object by one column, $2\pi/W$, about the vertical axis
through $o$, and let $\roll(A)$ shift every column of the atlas $A$ one to the right, cyclically. $R_z$ moves every
slot of \llatlas{} onto its right neighbor, $R_z s_{ij}=s_{i,j+1}$ (column indices modulo $W$), and the cost in \cref{eq:ot} does not change when
both point sets rotate. Hence:
\begin{proposition}\label{prop:equiv}
Rotating an object by $R_z$ turns its \llatlas{} $A$ into $\roll(A)$ with rotated offsets and log-covariances: every Gaussian moves one column to the right,
its offset and log-covariance rotate with it ($\delta\mapsto R_z\delta$, $\Lambda\mapsto R_z\Lambda R_z^\top$), and
its opacity and color stay the same. This holds whenever \cref{eq:ot} has a unique optimum and the center $o$ is kept fixed.
\end{proposition}
The optimum is not always unique, since two Gaussians can sometimes swap slots at equal cost. We test how
much this matters in an experiment: we rotate each of the 70 GaussianVerse test objects by 22.5$^\circ$, solve
\cref{eq:ot} again, and find that 99.97\% of the visible Gaussians move by exactly 8 columns on \llatlas{}, against 27\%
on the \emph{two-step layout}.

\subsection{Wan2.1 as an atlas generator}
\label{sec:wanatlas}
\Cref{fig:pipeline} shows how the generator is trained and used. In its top row, every training object, fitted with 3D
Gaussians from multi-view images, becomes an \llatlas{} $x_0$ (\cref{sec:atlas}). Wan2.1-T2V-1.3B~\cite{wan2025wan}
learns to denoise it with flow matching only. A generated atlas is decoded into 3D Gaussians and rendered as a
$360^\circ$ video by shifting its columns (\cref{sec:rotvideo}). The bottom row of \cref{fig:pipeline} shows the inside of the transformer
from left to right. We change only the layers that read and write the data.

On the left of \cref{fig:pipeline} (bottom), the noisy atlas $x_\sigma$ (\cref{sec:prelim}) enters as a video of one frame, $13{\times}128{\times}128$.
Instead of encoding it with Wan's VAE, we tokenize it directly, as \GA{} does with its UNet. A new patch embedding
(red), a $1{\times}P{\times}P$ convolution from 13 to 1536 channels, cuts it into $(H/P)(W/P)$ tokens, $32{\times}32{=}1024$
for $P{=}4$. Their rows and columns are still latitudes and longitudes. The prompt is encoded by Wan's frozen umT5-XXL
encoder~\cite{chung2023unimax} (gray) and its text MLP.

In the middle of \cref{fig:pipeline} (bottom), the 30 pretrained blocks (width 1536, yellow) are kept as they are. Each has full self-attention over all
tokens with 3D rotary position embeddings~\cite{su2021roformer} over (frame, row, column), cross-attention to the text, and a feed-forward
layer, all modulated by the timestep, \ie, the noise level $\sigma$ (blue).

On the right of \cref{fig:pipeline} (bottom), a new zero-initialized linear head (red) maps each token back to $13P^2$ values, which form the predicted
velocity $\hat v=v_\psi(x_\sigma,\sigma,y)$ on the grid. It is trained with \cref{eq:fm} on $x_0{=}A$. All weights of the transformer start from the
pretrained model, and \emph{all} of them are fine-tuned. For classifier-free guidance, 20\% of the captions are
dropped. This is our text-to-3D generator, \oursthreeD{}, which we compare with \GA{} in \cref{sec:exp}.

Unlike \GA{}, we use no rendering loss (\cref{fig:pipeline}, top). \GA{} adds a rendering loss to its diffusion loss: it renders
the clean atlas, estimated in one step, from one random ground-truth view and compares the render with that view (L1 on
color and on mask, and LPIPS~\cite{zhang2018lpips}). We train with $\mathcal L_{\mathrm{FM}}$ (\cref{eq:fm}) only. The atlas stores the fitted
Gaussians themselves, so a denoising loss on it already supervises every parameter of every Gaussian, and the target
images are renderings of the same object. We therefore expect a rendering loss to add little to image quality. \GA{} does not ablate its rendering loss, and we test it in \cref{sec:exp_repr}.

\subsection{Exact shift-rotation videos}
\label{sec:rotvideo}
\oursthreeD{} generates a single atlas, \ie, a video of one frame, and never uses the temporal axis of Wan2.1, which
video-based 3D generators rely on to keep the orbital views of an object consistent~\cite{voleti2024sv3d,chen2025v3d}.
\llatlas{} lets us build such views exactly in atlas space. By \cref{prop:equiv}, frame $t$ of a $T$-frame rotation
video of an object is its atlas rotated by $tW/T$ columns: the columns are shifted by $tW/T$, and the offset and
log-covariance of every slot are rotated by the same angle, so every Gaussian moves by $W/T$ columns per frame. To test
whether the temporal axis learns this rotation, and whether generating the whole video helps 3D generation, we train
\oursrot{}, a separate copy of the same model trained from the same pretrained weights on these videos ($T{=}8$, \ie, $45^\circ$ per frame). At
inference, each generated frame is rotated back. The per-slot mean of these frames is the generated 3D object, and their
per-slot variance measures how consistent they are. We compare \oursrot{} with \oursthreeD{} in \cref{sec:exp_time}.

\section{Experiments}
\label{sec:exp}\label{sec:setup}
In this section, we evaluate our approach on text-to-3D generation: we compare our generator with \GA{} under identical
data and compute (\cref{sec:exp_main}) and then validate its components (\cref{sec:exp_repr}).

\paragraph{Implementation details} Each atlas holds $N{=}16{,}384$ Gaussians on a $128{\times}128$ grid; the sphere
radius is $r{=}0.371$ (\cref{eq:grid}), the mean RMS radius of the centered \objset{} training objects, for both datasets.
We initialize the transformer from Wan2.1-T2V-1.3B and fine-tune all of its weights (\cref{sec:wanatlas}) with AdamW~\cite{loshchilov2019adamw}, lr
$10^{-4}$ ($10^{-3}$ for the new patch embedding and head). We train on two datasets, summarized in \cref{tab:data}.
\textbf{\gvset}: the aesthetic subset of the GaussianVerse fits released with \GA{}~\cite{xiang2025gaussianatlas}
(81{,}545 training objects, 16{,}384 Gaussians each). Each method is trained on it for 30K steps at global batch 64
(1.92M samples) on 4 A100 GPUs each (the two methods side by side on one 8-GPU node), 72 GPU-hours for ours and 81 for \GA{}, despite our larger backbone (1.3B vs.\ 0.87B
parameters). \textbf{\objset}: 5{,}677 Objaverse~\cite{deitke2023objaverse} objects with Cap3D~\cite{luo2023cap3d}
captions, each fitted coarse to fine with 16{,}384 Gaussians from 100 Blender renders (held-out-view PSNR median
36.7\,dB). Each model is trained on it for 16K steps at global batch 4 (64K samples) on one RTX A6000; the 128K-sample
runs use the same steps on two GPUs (global batch 8), and \oursrot{} the same steps and batch on 8-frame rotation
videos (four GPUs). \textbf{Test}: 100 held-out objects and their captions, never used for training by any method (the
70 that also occur in GaussianVerse are removed from \gvset). In \cref{tab:data}, \emph{visible} is the number of
Gaussians per object with opacity above 0.005, \emph{size} the median over objects of the median Gaussian size (the
largest standard deviation of a Gaussian, for objects scaled to radius 0.5), and \emph{words} the length of a caption;
for \gvset, visible and size are estimated on 8{,}000 random objects.
\begin{table}[!h]\centering\footnotesize\setlength{\tabcolsep}{2.7pt}
\caption{\textbf{Statistics of the two datasets} (mean$\pm$std; size: median).}
\label{tab:data}
\begin{tabular}{lcccc}\toprule
Data & Objects & Visible & Size & Words \\\midrule
\gvset{} (aesthetic) & 81{,}545 & 16{,}382$\pm$67 & 0.0089 & 14.6$\pm$8.4 \\
\objset{} (our fits) & 5{,}677 & 16{,}127$\pm$481 & 0.0088 & 12.9$\pm$7.2 \\
\bottomrule\end{tabular}\end{table}

\begin{table}[t]\centering\footnotesize\setlength{\tabcolsep}{1.3pt}
\caption{\textbf{Text-to-3D on both datasets.} Our model is better than \GA{} in text alignment and image quality on
both datasets and at every number of training samples.}
\label{tab:main_gv}\label{tab:main_obj}
\begin{tabular}{llccccccc}\toprule
Data & Method & CLIP-L$\uparrow$ & CLIP-B$\uparrow$ & VQA$\uparrow$ & FID$\downarrow$ & KID$\downarrow$ & CD$\downarrow$ & F$\uparrow$ \\\midrule
\gvset & \GA{}~\cite{xiang2025gaussianatlas} & 15.47 & 23.08 & 0.367 & 208.2 & 130.7 & -- & -- \\
1.92M & \oursthreeD{} & \textbf{18.83} & \textbf{25.23} & \textbf{0.456} & \textbf{153.8} & \textbf{43.6} & -- & -- \\\midrule
\objset & \GA{} & 11.85 & 17.40 & 0.142 & 277.6 & 214.4 & \textbf{0.099} & 0.275 \\
64K & \oursthreeD{} & \textbf{13.19} & \textbf{18.88} & \textbf{0.213} & \textbf{195.6} & \textbf{74.0} & 0.121 & \textbf{0.292} \\\midrule
\objset & \GA{} & 12.19 & 18.25 & 0.195 & 262.9 & 192.6 & \textbf{0.098} & 0.296 \\
128K & \oursthreeD{} & \textbf{15.03} & \textbf{20.90} & \textbf{0.298} & \textbf{181.7} & \textbf{74.5} & \textbf{0.098} & \textbf{0.354} \\
\bottomrule\end{tabular}\end{table}

\begin{figure*}[t]\centering
\includegraphics[width=\textwidth]{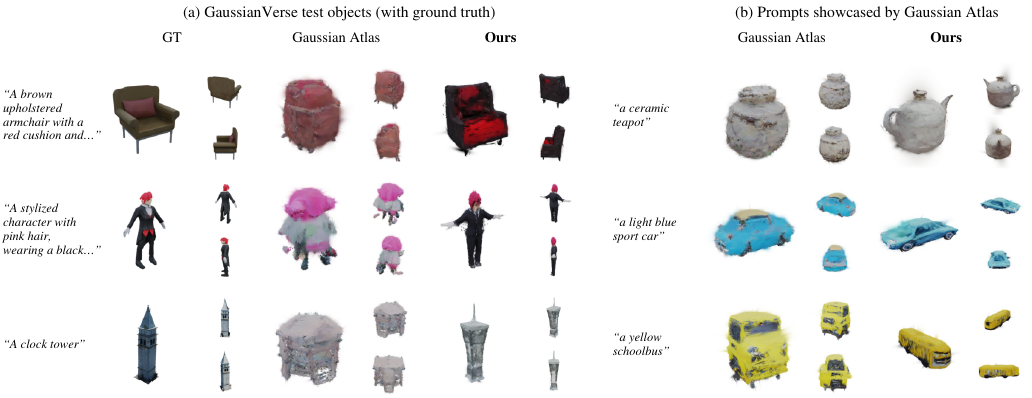}
\caption{\textbf{Qualitative comparison on \gvset.} Our objects have the parts the prompts ask for; those of \GA{}
are fuzzy blobs.}
\label{fig:qual_t1}
\end{figure*}

For inference, we start from noise in the shape of an atlas and integrate the learned ODE with UniPC in 50 steps
(\cref{sec:prelim}); each test prompt is sampled once (seed = prompt index). We use guidance 3.5 (\GA's setting) on
\objset; on GV-81K, each method uses its best guidance (3.5 for \GA, 2.0 for ours). A generated atlas is decoded into 3D Gaussians and rendered with
gsplat~\cite{ye2025gsplat} from 20 views at 256\,px (16 around the object at 20$^\circ$ elevation, 4 at 45$^\circ$).

\paragraph{Metrics} Following \GA{}, we measure how well the generated objects follow the prompts. \textbf{Text
alignment}: CLIP score~\cite{radford2021clip}, the cosine similarity ($\times100$) between the CLIP embeddings of a
render and of the prompt (CLIP-L and CLIP-B in the tables, with ViT-L/14 and ViT-B/32), and
VQAScore~\cite{lin2024vqascore} (VQA in the tables), the probability that a vision-language model answers ``yes'' to
whether the render shows the prompt, which handles prompts with several attributes better; both are averaged over the
20 views. Because each test prompt is the caption of a held-out object, we also compare the generated objects with
these objects. \textbf{Image quality}: FID~\cite{heusel2017fid} and KID~\cite{binkowski2018kid}
(clean-fid~\cite{parmar2022cleanfid}) measure how far the renders of the generated objects are, as a set, from renders
of the test objects' fits made in the same way (100 objects, 2{,}000 images per set; for \gvset{} models, the 70 test
objects it contains, with their GaussianVerse fits as reference, 1{,}400 images per set; both atlases store these fits
losslessly); KID, reported $\times10^3$ in all tables, is unbiased for small sets. \textbf{Geometry}: Chamfer distance
(CD) and F-score (F, at threshold $\tau{=}0.05$) between the centers of the visible Gaussians and the source object, at
the best of 64 rotations about the vertical axis.

\paragraph{Comparisons} We compare our generator with \GA{}, which also generates 3D Gaussians as a 2D atlas with a
pretrained 2D diffusion model. As its training code and weights were not available to us, we re-implement it
faithfully from the paper (SD-2.1 UNet~\cite{rombach2022ldm} in pixel space, \emph{two-step layout}, v-prediction, rendering
loss, EMA, lr $5{\times}10^{-5}$, adaptive DPM-Solver++~\cite{lu2025dpmsolverpp}). To isolate the generator,
both methods use identical objects, captions, split, Gaussian count, steps and global batch, and none uses rotation
augmentation. For qualitative comparison only, we also use the 24 prompts showcased by \GA{}, which have no ground
truth.

\subsection{Results}
\label{sec:exp_main}

\paragraph{Qualitative results} \Cref{fig:qual_t1} shows text-to-3D results of the final \gvset{} models (1.92M samples, seed = prompt
index) for test objects with their ground truth (a) and for
prompts showcased by \GA{}~\cite{xiang2025gaussianatlas} (b), each from one large and two small views $120^\circ$ apart.
\GA's samples are fuzzy, without the parts the prompts ask for, and
many of them are rounded boxes: the armchair, the character and the clock tower in (a), the teapot and the school bus
in (b). Ours have these parts in all three views: the armchair has armrests and a seat, the character arms, legs and
pink hair, the tower a spire, the teapot a spout and a handle, and the sport car wheels. Their edges are also sharper, without \GA's fuzzy halo.
Our objects thus follow the prompts more closely than \GA's.

\begin{figure}[t]\centering
\includegraphics[width=\linewidth]{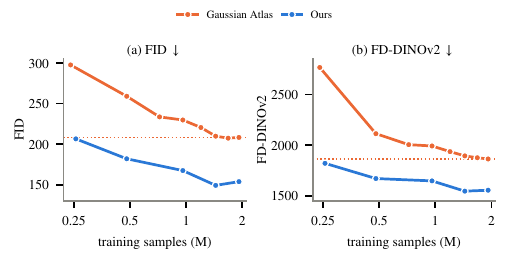}
\caption{\textbf{Training efficiency on \gvset.} Our model reaches the final quality of \GA{} (dotted) with
7.5$\times$ fewer training samples and stays ahead.}
\label{fig:scaling}
\end{figure}
\paragraph{Quantitative results} \Cref{tab:main_gv} compares the two generators on both datasets. On \gvset{} (top),
after 1.92M training samples each, our model outperforms \GA{} on every metric, by a wide margin in FID and KID. On the
smaller \objset{} (bottom), after 64K and 128K training samples, it is again better in text alignment and image
quality. Only the Chamfer distance of \GA{} is lower after 64K samples, and after 128K the two are tied. This supports
our claim: under identical data and compute, the video diffusion transformer is the better atlas generator, on both
datasets.

\paragraph{Training efficiency} \Cref{fig:scaling} shows FID and FD-DINOv2~\cite{stein2023exposing} at the checkpoints
saved while both models are trained for the same 1.92M samples on \gvset. Our model reaches the final FID of \GA{} after
256K samples, \ie with 7.5$\times$ fewer samples and 8$\times$ fewer GPU-hours (10 of our 72 GPU-hours, against
all 81 of \GA), and
is clearly better from 480K samples on. FD-DINOv2, computed on DINOv2~\cite{oquab2024dinov2} features,
which agrees better with human judgments, shows the same (right). Our model thus reaches the quality of \GA{} with far
less training.

\subsection{Discussions and ablations}
\label{sec:exp_repr}\label{sec:exp_time}

\begin{table}[t]\centering\footnotesize\setlength{\tabcolsep}{1.4pt}
\newcommand{\y}{\checkmark}\newcommand{\n}{--}
\caption{\textbf{Ablation on \objset.} Which of our components each run uses (top: added cumulatively to \GA's
recipe; bottom: other combinations). The video transformer gives the largest gain;
the rendering loss does not improve the image quality of either generator.}
\label{tab:repr}
\begin{tabular}{lccccccccc}\toprule
& Video & Lat-- & & Render & & & & & \\
& DiT & long & $\logm\Sigma$ & loss & CLIP-L$\uparrow$ & VQA$\uparrow$ & FID$\downarrow$ & CD$\downarrow$ & F$\uparrow$\\\midrule
\rowcolor{gray!18}\GA{} & \n & \n & \n & \y & 11.85 & 0.142 & 277.6 & 0.099 & 0.275 \\
& \y & \n & \n & \y & 13.05 & 0.174 & 234.4 & 0.116 & 0.287 \\
& \y & \y & \n & \y & 14.15 & 0.182 & 247.7 & 0.132 & 0.240 \\
& \y & \y & \y & \y & 12.75 & 0.167 & 216.4 & 0.118 & 0.282 \\
\rowcolor{blue!10}\oursthreeD{} & \y & \y & \y & \n & 13.19 & 0.213 & \textbf{195.6} & 0.121 & 0.292 \\\midrule
& \n & \n & \n & \n & 11.38 & 0.208 & 277.0 & \textbf{0.087} & \textbf{0.358} \\
& \y & \n & \n & \n & 12.79 & 0.191 & 214.7 & 0.135 & 0.246 \\
& \y & \y & \n & \n & 12.24 & 0.201 & 212.5 & 0.131 & 0.264 \\
& \y & \n & \y & \n & 13.06 & \textbf{0.217} & 199.9 & 0.119 & 0.291 \\
& \y & \y & \y & $\times0.1$ & 14.12 & 0.195 & 200.3 & 0.123 & 0.255 \\
& \y & \y & \y & 4 views & \textbf{14.21} & 0.198 & 201.5 & 0.107 & 0.320 \\
\bottomrule\end{tabular}\end{table}

We validate our approach from four perspectives: the generator, the atlas, the pretrained weights and the temporal
axis. Most ablations use \cref{tab:repr}, which swaps each of our components for \GA's on \objset{} (64K samples, same
data and compute): the video
transformer instead of \GA's UNet, the latitude--longitude layout instead of \GA's \emph{two-step layout} (\cref{sec:atlas}; its
evenly spread slots come from a Fibonacci sphere, as in \GA, for the UNet and from equal-area rings for the
transformer), the log-covariance instead of scale + quaternion, and dropping \GA's rendering loss. The top rows add
our components to \GA's recipe one after another; the bottom rows are other combinations, including a weaker
rendering loss ($\times0.1$) and four rendered views per step.

\begin{figure}[t]\centering
\includegraphics[width=\linewidth]{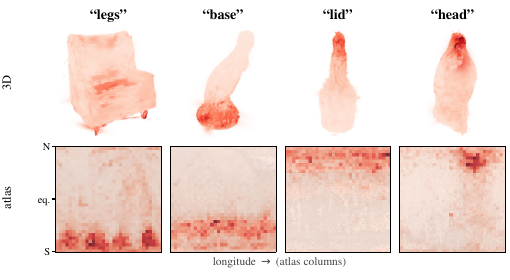}
\caption{\textbf{Attention can be read directly on the \llatlas{}:} the cross-attention of a part word, on the
generated object (top) and on its atlas (bottom), lies at the expected latitude, e.g., the four legs of an armchair.}
\label{fig:xattn}
\end{figure}
\begin{figure*}[t]\centering
\includegraphics[width=\textwidth]{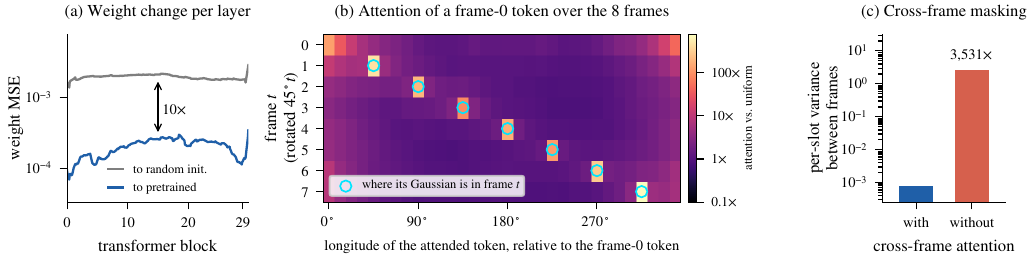}
\caption{\textbf{Inside the video transformer.} (a) Fine-tuning keeps its blocks close to the pretrained weights.
(b) Generating 8-frame rotation videos (\oursrot), each token attends to where its Gaussian moves. (c) Without this
attention, the frames disagree.}
\label{fig:attn}
\end{figure*}

\paragraph{Image quality comes from the generator, not from the rendering loss} Rendering losses are a common way to
supervise generated Gaussians, and \GA{} trains its UNet with one. Since FID is computed on renders, one would expect a
rendering loss to improve it. We test this by toggling the rendering loss and swapping the generator. As shown in \cref{tab:repr}, the video transformer gives the largest step in FID, both with the
rendering loss (first vs.\ second row) and without it (sixth vs.\ seventh row). It also makes the generated objects
prompt-specific, whereas \GA{} produces a template that varies mostly in color (also visible in \cref{fig:qual_t1}). The
rendering loss, in contrast, improves FID in none of the pairs that differ only in it. Adding it to our final recipe
(fifth vs.\ fourth row) worsens FID and VQAScore. A weaker rendering loss or four rendered views per step (last two rows)
still slightly worsen FID and VQAScore, although they raise CLIP-L, and four views also improve the geometry. Removing it
from \GA's UNet (sixth vs.\ first row) leaves FID unchanged, improves VQAScore and geometry, and slightly lowers CLIP-L.
A plausible reason is that the atlas stores the fitted Gaussians themselves, so the denoising loss of either
generator already supervises every parameter of every Gaussian, whereas the rendering loss pulls the renders of the
one-step estimate of the clean atlas, a blurry average of plausible objects at high noise, towards one ground-truth
view. This indicates that the atlas alone is enough supervision, so no rendering loss is needed, and that the gain over
\GA{} comes from the generator.

\paragraph{\llatlas{} costs no quality and makes the atlas readable} \llatlas{} changes \GA's layout and
the way it stores covariances (\cref{sec:atlas}). We measure what each change does to quality with \cref{tab:repr} and
what the layout adds with \cref{fig:xattn}. As shown in \cref{tab:repr}, the layout matters little for quality. Without
the rendering loss, the latitude--longitude layout and the \emph{two-step layout} give similar FID, both with scale +
quaternion and with the log-covariance. Only with the rendering loss and scale + quaternion is our layout worse. The
log-covariance, in contrast, improves image quality. In our final recipe, replacing it by scale + quaternion worsens
FID, CLIP-L and VQAScore, and it also improves FID on the \emph{two-step layout} and with the rendering loss. What the
layout adds is structure: rotations are exact column shifts (\cref{prop:equiv}), and the atlas can be read directly.
For \cref{fig:xattn}, we take the cross-attention from the atlas tokens to one word of the prompt in our final \gvset{}
model, averaged over heads, blocks 10--29 of 30 and denoising steps 10--45 of 50. Each token's value is given to the
$4{\times}4$ slots it covers, and the part words were chosen from the test prompts before looking at the maps. As shown
in \cref{fig:xattn}, the attention of the word ``legs'' marks the four legs of an armchair as four spots in the southern
rows, about 90$^\circ$ apart. Over the test prompts, all 7 words that name a bottom part (such as legs, base and wheels)
attend on average to the southern rows, and all 4 that name a top part (such as lid, head and neck) to the northern
rows. This indicates that \llatlas{} adds structure at no cost in quality.

\begin{table}[t]\centering\footnotesize\setlength{\tabcolsep}{4pt}
\caption{\textbf{Pretrained vs.\ random initialization} of the same architecture. The pretrained weights help text
alignment throughout, and image quality when data are scarce or training is short.}
\label{tab:init}
\begin{tabular}{llcccc}\toprule
 & & \multicolumn{2}{c}{FID$\downarrow$} & \multicolumn{2}{c}{VQA$\uparrow$} \\\cmidrule(lr){3-4}\cmidrule(lr){5-6}
Data & Samples & random & pretrained & random & pretrained \\\midrule
\objset & 64K & 228.9 & \textbf{195.6} & 0.170 & \textbf{0.213} \\\midrule
\gvset & 480K & 199.4 & \textbf{181.9} & 0.320 & \textbf{0.398} \\
 & 960K & \textbf{161.8} & 167.4 & 0.371 & \textbf{0.449} \\
 & 1.44M & 156.0 & \textbf{149.2} & 0.384 & \textbf{0.472} \\
 & 1.92M & \textbf{146.7} & 153.8 & 0.408 & \textbf{0.456} \\
\bottomrule\end{tabular}\end{table}

\paragraph{Pretraining speeds up training and improves text alignment} Following
\GA{}, we test this in two ways: we train the same architecture from random initialization with an identical recipe,
and we compare the fine-tuned weights of each layer with the pretrained weights and with a random initialization (mean
squared difference). As
shown in \cref{tab:init}, the pretrained model follows the text better at every checkpoint. In image quality, it helps
when data are scarce (\objset{} row) or training is short (\gvset, 480K row); in the 960K, 1.44M and 1.92M rows,
neither initialization is consistently better in FID. As shown in \cref{fig:attn}~(a), every layer stays far closer to the pretrained weights than to a random
initialization, most of all in the first blocks: fine-tuning adapts the pretrained network rather than replacing it.
With \cref{tab:init}, this indicates that the pretrained weights give a better starting point, which speeds up training and improves text alignment, while the final image quality comes from the
architecture and its training objective: from random initialization, the same model also ends far ahead of \GA{}
(\cref{tab:main_gv,tab:init}).

\paragraph{The temporal axis learns the rotation, yet one frame suffices} In the rotation videos of \oursrot{}
(\cref{sec:rotvideo}), every Gaussian moves by 16 atlas columns per frame. As shown in \cref{fig:attn}~(b), a token of
frame 0 attends to the one token its Gaussian has moved to in each frame (head-averaged attention in the last ten
blocks, 8 prompts). When we mask this cross-frame attention at inference, the per-slot variance between the de-rotated
frames grows by more than three orders of magnitude (\cref{fig:attn}~(c)). The temporal axis thus learns the rotation.
\begin{table}[t]\centering\footnotesize\setlength{\tabcolsep}{2.2pt}
\caption{\textbf{One frame vs.\ eight frames on \objset} (64K samples). The single-frame model is better and cheaper.}
\label{tab:rot}
\begin{tabular}{lccccccc}\toprule
Model & Frames & CLIP-L$\uparrow$ & VQA$\uparrow$ & FID$\downarrow$ & KID$\downarrow$ & Train$\downarrow$ & Video$\downarrow$ \\\midrule
\oursthreeD{} & 1 & \textbf{13.19} & \textbf{0.213} & \textbf{195.6} & \textbf{74.0} & \textbf{1$\times$} & \textbf{4.0\,s} \\
\oursrot{} & 8 & 10.79 & 0.145 & 217.9 & 131.8 & 6.7$\times$ & 25.1\,s \\
\bottomrule\end{tabular}\end{table}

Yet this does not improve the 3D object. As shown in \cref{tab:rot}, with the same objects, steps and batch on \objset,
\oursrot{} is worse than \oursthreeD{} in text alignment and image quality. It is also more expensive. One training
sample takes 6.7$\times$ the GPU time on the same GPU, and a $360^\circ$ video takes 6$\times$ longer to generate on an
A100 with 50 sampling steps, where \oursthreeD{} generates one atlas and then shifts, decodes and renders it. The frames
of \oursrot{} agree with each other (\cref{fig:attn}~(c)), so the gap does not come from averaging them but from the
frames themselves. \oursrot{} has to generate eight frames and keep them consistent, although the seven extra frames
carry no information beyond frame 0. This indicates that a single \llatlas{} frame suffices. The temporal axis is then
free for what the atlas cannot express, such as motion in 4D generation.

\FloatBarrier
\section{Limitations and Conclusion}
\label{sec:conclusion}

\paragraph{Limitations} Our comparison is under identical data and compute. In absolute terms, system-level methods
trained on far larger data remain ahead, and \GA{} is our re-implementation, since its code and weights are not available, trained on GV-81K with
3\% of its original budget. Whether our advantage holds at that scale remains to be tested. We test one
video transformer, Wan2.1, and compare it with \GA's image UNet but not with an image transformer of similar size.

\paragraph{Conclusion} This paper repurposes the video diffusion transformer Wan2.1 as a Gaussian atlas generator,
trained with its flow-matching objective alone. We introduce \llatlas{}, on which a rotation is an exact column shift
and the model's attention can be read on the object. Under identical data and compute, our model surpasses our
re-implementation of Gaussian Atlas with far less training. Our analyses show that the atlas alone is enough
supervision, so no rendering loss is needed. The generator drives image quality, while the pretrained video weights
mainly speed up training and improve text alignment. Finally, a single atlas frame suffices, which leaves the temporal
axis free for 4D Gaussian motion.

\section*{Acknowledgments}
This material is based upon work supported by the U.S. National Science Foundation under Award No.~2553446. Any
opinions, findings, and conclusions or recommendations expressed in this material are those of the author(s) and do not
necessarily reflect the views of the U.S. National Science Foundation.
{
    \small
    \bibliographystyle{ieeenat_fullname}
    \bibliography{main}
}

\clearpage
\maketitlesupplementary
\setcounter{section}{0}\renewcommand{\thesection}{\Alph{section}}
\renewcommand{\thefigure}{S\arabic{figure}}\renewcommand{\thetable}{S\arabic{table}}\renewcommand{\theequation}{S\arabic{equation}}

This supplementary material gives implementation details (\cref{sec:supp_impl}), examples of pretrained and random
initialization during training (\cref{sec:supp_transfer}), the attention maps of \oursrot{} (\cref{sec:supp_attn}), the proof
of Proposition~1 (\cref{sec:supp_proof}), and additional qualitative results (\cref{sec:supp_qual}). Figure, table,
equation and section numbers without the prefix S refer to the main paper.

\section{Implementation details}
\label{sec:supp_impl}
This section gives the details that Sec.~4 of the main paper leaves out.

\paragraph{Data} \objset{} starts from 5{,}788 Objaverse objects, which we fit coarse to fine with L1 and SSIM losses
on their renders. A fit without any visible Gaussian is repeated with an additional mask loss and an initialization
from the visual hull. After removing the test objects, the uncaptioned objects and 5 failed fits, 5{,}677 training
objects remain. For \gvset{}, we use the GaussianVerse fits as released, without refitting. On both datasets and for
both methods, objects are normalized to
$[-0.5,0.5]^3$, and Gaussians outside $[-0.6,0.6]^3$ are removed as floaters. Objects with more than $N$ Gaussians keep
the $N$ with the largest product of opacity and volume, and objects with fewer are padded with copies of their smallest
Gaussians at opacity logit $-10$.

\paragraph{\GA{} re-implementation} Neither the training code nor the weights of \GA{} are public, so we follow its
paper, which fine-tunes a latent-diffusion checkpoint trained on LAION-5B with CLIP text encodings and
v-parameterization. Stable Diffusion 2.1 (768, v-prediction, OpenCLIP ViT-H/14) is the public checkpoint with
all three properties, and we use its UNet without the VAE and its 77-token text encodings. The slots of the \emph{two-step layout}
are 16{,}384 points on a Fibonacci sphere, and the second transport maps their equirectangular projection to the grid. Each slot stores offset (3), color (3), opacity (1), scale (3) and quaternion (4), 14 channels in all. The
pretrained UNet reads and writes 4-channel latents, so, as in \GA{}, each 3-channel attribute is padded with the
opacity to four channels, which gives four groups of four. The input and output convolutions are repeated once per
group, with the input weights scaled by 1/4, and the four opacity copies are averaged when decoding.
Atlases are standardized with the pixel-wise mean and standard deviation of the training set. The objective of
\GA{} adds color, mask and LPIPS rendering losses to the diffusion loss, with weights $\lambda_{\mathrm{diff}}{=}1$,
$\lambda_{\mathrm{rgb}}{=}10$, $\lambda_{\mathrm{mask}}{=}1$ and $\lambda_{\mathrm{lpips}}{=}1$. As in \GA{}, the
rendering losses use one random ground-truth view per sample,
out of 40 renders of the fit on \gvset{} and the 100 Blender renders on \objset{}. The noise schedule is that of latent
diffusion (1000 steps, scaled-linear $\beta$ from 0.00085 to 0.012). We train with AdamW (weight decay 0.01, no
warm-up), gradient clipping 1.0, bf16 autocast with fp32 master weights and an EMA with decay
$\min(0.9999,\,(1+u)/(10+u))$ at step $u$. Text encodings are zeroed with probability 0.2. Sampling uses the official
DPM-Solver++ implementation (adaptive step size, order 2) with the EMA weights and the zero encoding as the
unconditional input.

\paragraph{Our model} We use the Diffusers weights of Wan2.1-T2V-1.3B and umT5 encodings of up to 512 tokens. Training
uses bf16 with fp32 master weights, AdamW without weight decay, gradient clipping 1.0, a constant learning rate after
100 warm-up steps, and no EMA. A dropped caption is replaced by the encoding of the empty string. The atlas channels are
standardized with their mean and standard deviation over the training set. The random-initialization control of Tab.~4 uses Wan's default initialization. \oursrot{} processes 8 frames
of $32{\times}32$ tokens per video, one video per GPU.

\paragraph{Evaluation} Renders use a white background. VQAScore uses the clip-flant5-xxl model, and FID and KID use
Inception features in the ``clean'' mode of clean-fid. A Gaussian counts as visible if its opacity is above 0.1
when we compute the Chamfer distance, the F-score and the center $o$. In Tab.~1 and in the rotation test of Sec.~3.2,
the threshold is 0.005.

\paragraph{Guidance} \Cref{tab:guidance} lists FID and KID on \gvset{} for six guidance values, at 960K training
samples and for the final models (1.92M). For the final models, our model has a lower FID at every guidance value (at
most 203.3) than \GA{} at its best one (207.5). At 960K, our FID is lower at every value except 5.0. Tab.~2 uses the values that are
best at 960K (3.5 for \GA{} and 2.0 for ours).

\begin{table}[t]\centering\footnotesize\setlength{\tabcolsep}{3pt}
\caption{\textbf{FID and KID at different guidance values} on \gvset{} (the best of each row in bold; KID $\times10^3$).}
\label{tab:guidance}
\begin{tabular}{lllcccccc}\toprule
Samples & Method & & 1.0 & 1.5 & 2.0 & 2.5 & 3.5 & 5.0 \\\midrule
960K & \GA & FID & 261.7 & 248.6 & 239.7 & 234.5 & \textbf{229.7} & 232.6 \\
 & & KID & 230.2 & 202.5 & 185.1 & 172.5 & 159.2 & \textbf{158.2} \\
 & \oursthreeD & FID & 182.4 & 171.0 & \textbf{167.4} & 173.0 & 198.7 & 233.1 \\
 & & KID & 75.4 & 59.7 & \textbf{55.5} & 60.5 & 85.0 & 118.5 \\\midrule
1.92M & \GA & FID & 246.9 & 232.5 & 224.2 & 217.0 & 208.2 & \textbf{207.5} \\
 & & KID & 203.1 & 176.8 & 160.2 & 146.8 & 130.7 & \textbf{122.9} \\
 & \oursthreeD & FID & 161.7 & 156.0 & 153.8 & \textbf{151.0} & 161.9 & 203.3 \\
 & & KID & 54.0 & 46.0 & 43.6 & \textbf{41.5} & 51.8 & 90.5 \\
\bottomrule\end{tabular}\end{table}

\paragraph{Hardware and compute} The \objset{} runs and all evaluations use a server with two NVIDIA RTX A6000 GPUs
(48\,GB). On one GPU, 16K steps take 5.5\,h for our model (1.24\,s/step) and 6.3\,h for \GA{} (1.41\,s/step). The
\gvset{} runs use a server with eight NVIDIA A100-SXM4 GPUs (80\,GB). Our model and \GA{} each train data-parallel on 4
of them with 16 samples per GPU, and the random-initialization control on all 8 with 8 samples per GPU. The 30K steps
take 18.1\,h for our model and 20.3\,h for \GA{} (median step times 2.17\,s and 2.43\,s). We build the atlases on the CPU
and use PyTorch 2.9.1, CUDA 12.8 and gsplat.

\section{Pretrained vs.\ random initialization}
\label{sec:supp_transfer}
\begin{figure}[t]\centering
\includegraphics[width=\linewidth,trim=0 113.49 0 0,clip]{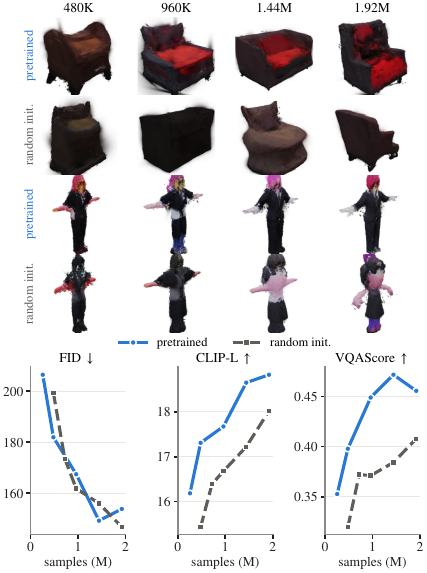}
\caption{\textbf{Fine-tuning from pretrained Wan vs.\ training from random initialization} on \gvset{}: the armchair
and the character of Fig.~3\,(a) at increasing numbers of training samples, one view each.}
\label{fig:transfer}
\end{figure}

\Cref{fig:transfer} complements Tab.~4 with two test objects during training. Both
models end with a recognizable armchair and character, but the pretrained model gets prompted attributes earlier. Its
armchair has the red cushion from 960K samples on, and its character has red, pink or purple hair at every checkpoint.
With random initialization, the armchair never gets the cushion, and the character has dark hair with only a purple
patch at 1.92M.

\section{Attention maps of \oursrot{}}
\label{sec:supp_attn}
\begin{figure*}[t]\centering
\includegraphics[width=\textwidth]{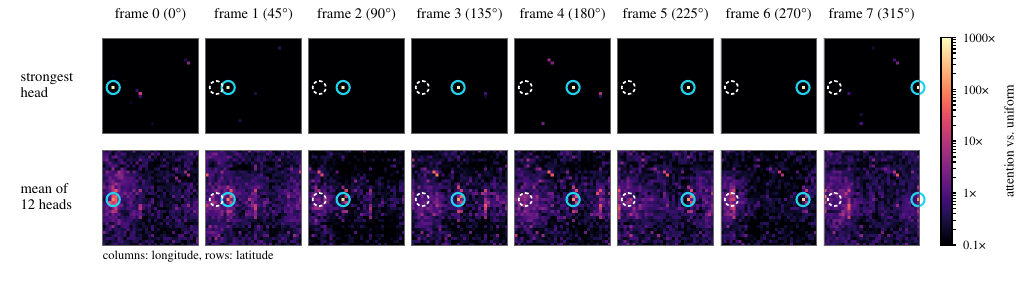}
\caption{\textbf{Attention of one frame-0 token over the 8 frames of a rotation video} (\oursrot, block 25, at 90\%
of denoising; relative to uniform attention). Cyan circle: the token its Gaussian has moved to. White dashed circle:
its original position.}
\label{fig:attn_track}
\end{figure*}

\Cref{fig:attn_track} complements Fig.~6\,(b) with the attention of a single token over whole frames. \oursrot{}
generates 8 frames, each rotated by a further $45^\circ$, so every Gaussian moves 4 token columns to the right per
frame. We pick one token of frame 0, marked by the cyan circle, and show how much attention it gives to each of the
$32{\times}32$ tokens of every frame, as a multiple of uniform attention. In the later frames, the cyan circle marks the
token its Gaussian has moved to, and the white dashed circle marks its original position. In the strongest head (top
row), the head that puts the largest share of its attention on the moved token, nearly all attention falls inside the
cyan circle, which moves 4 columns per frame, while the original position stays dark. Averaged over the 12 heads
(bottom row), the moved token is still the brightest token of every frame, with 85 to 544 times uniform attention. The model
has thus learned which token of each frame holds the same Gaussian.

\begin{figure}[t]\centering
\includegraphics[width=0.8\linewidth]{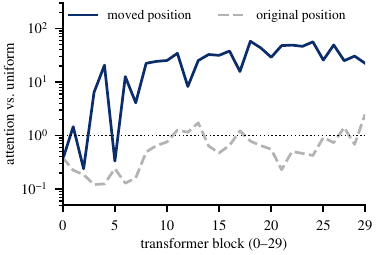}
\caption{\textbf{Attention of frame-0 tokens to the moved and to the original position of their Gaussian, per block}
(\oursrot, 8 prompts, at 90\% of denoising; relative to uniform attention, dotted line).}
\label{fig:attn_stats}
\end{figure}

\Cref{fig:attn_stats} shows in which blocks this correspondence forms, over 8 prompts. In blocks 0, 2 and 5, the
moved and the original position receive about the same attention. From block 6 on, every block puts at least
7$\times$ more attention on the moved position than on the original one.


\section{Proof of Proposition 1}
\label{sec:supp_proof}
Proposition~1 of the main paper states: \emph{rotating an object by $R_z$ turns its \llatlas{} $A$ into $\roll(A)$ with
rotated offsets and log-covariances: every Gaussian moves one column to the right, its offset and log-covariance rotate
with it ($\delta\mapsto R_z\delta$, $\Lambda\mapsto R_z\Lambda R_z^\top$), and its opacity and color stay the same. This
holds whenever Eq.~(2) has a unique optimum and the center $o$ is kept fixed.}

\paragraph{Setting} We use the notation of Sec.~3.2. The rotated object has the Gaussians
$g'_k=(o+R_z(\mu_k-o),\,R_z\Sigma_kR_z^\top,\,\alpha_k,\,c_k)$ with the same center $o$. Its colors do not change
because they are view-independent. For an assignment $\gamma\in S_N$, $C(\gamma)$ is its cost in Eq.~(2) for the
original object and $C'(\gamma)$ its cost for the rotated object. The map $\eta(i,j)=(i,\,(j{+}1)\bmod W)$ moves a slot
one column to the right, so that $\roll(A)_{\eta(i,j)}=A_{ij}$. Slot $(i,j)$ holds the Gaussian $g_k$ with
$\gamma^\star(k)=(i,j)$ and stores its 13 channels
\begin{equation}
\begin{aligned}
A_{ij}&=\big(\delta,\ \Lambda,\ \operatorname{logit}\alpha_k,\ \operatorname{logit}c_k\big),\\
\delta&=\mu_k-o-s_{ij},\qquad \Lambda=\logm\Sigma_k ,
\end{aligned}
\label{eq:slot}
\end{equation}
where $\Lambda$ is stored as its six distinct entries (the off-diagonal ones scaled by $\sqrt2$) and
$\operatorname{logit}x=\log\frac{x}{1-x}$. The proof has three steps.

\paragraph{Step 1: the grid maps onto itself} $R_z\,s_{ij}=s_{\eta(i,j)}$. By Eq.~(3), $s_{ij}$ has polar angle
$\theta_i$ and azimuth $\phi_j=2\pi j/W$. $R_z$ keeps the polar angle and adds $2\pi/W$ to the azimuth, which gives
$\phi_{j+1}$. For $j=W{-}1$ the new azimuth is $2\pi$, the same as $\phi_0=0$.

\paragraph{Step 2: the optimal assignment shifts by one column} Take any assignment $\gamma$ of the original object
and shift it, so that $\eta\circ\gamma$ gives every Gaussian the slot one column to the right. By Step~1, the
slot of $g'_k$ is then $s_{\eta(\gamma(k))}=R_z\,s_{\gamma(k)}$, and since a rotation preserves lengths, the cost for the
rotated object is
\begin{equation*}
C'(\eta\circ\gamma)=\textstyle\sum_k\big\|R_z(\mu_k-o-s_{\gamma(k)})\big\|_2^2=C(\gamma).
\end{equation*}
Every assignment $\gamma'$ of the rotated object is such a shift, of $\gamma=\eta^{-1}\circ\gamma'$. The shift thus
pairs the assignments of the two objects one to one at equal cost, and $\gamma$ is optimal for the original object
exactly when $\eta\circ\gamma$ is optimal for the rotated one. If $\gamma^\star$ is the unique optimum, so is
$\eta\circ\gamma^\star$ for the rotated object. Each $g'_k$ therefore sits one column to the right of $g_k$, and the new
atlas $A'$ has the layout of $\roll(A)$.

\paragraph{Step 3: the contents of a slot} Let $g_k$ be in slot $(i,j)$ of $A$, so that $g'_k$ is in slot $\eta(i,j)$
of $A'$. By \cref{eq:slot} and Step~1, its offset is
\begin{equation*}
\delta'=R_z(\mu_k-o)-s_{\eta(i,j)}=R_z(\mu_k-o)-R_z\,s_{ij}=R_z\,\delta .
\end{equation*}
For the log-covariance, write $\Sigma_k=U\,\mathrm{diag}(\kappa)\,U^\top$ with $U$ orthogonal. Since $R_zU$ is also
orthogonal, $R_z\Sigma_kR_z^\top=(R_zU)\,\mathrm{diag}(\kappa)\,(R_zU)^\top$ is again an eigendecomposition, and
\begin{equation*}
\logm(R_z\Sigma_kR_z^\top)=(R_zU)\,\mathrm{diag}(\log\kappa)\,(R_zU)^\top=R_z\Lambda R_z^\top .
\end{equation*}
Opacity and color do not change. Hence
\begin{equation*}
A'_{\eta(i,j)}=\big(R_z\delta,\ R_z\Lambda R_z^\top,\ \operatorname{logit}\alpha_k,\ \operatorname{logit}c_k\big),
\end{equation*}
which is the proposition. \hfill$\square$

\paragraph{Remarks} (i)~\emph{Larger rotations.} Applying the proposition $m$ times shows that a rotation by $2\pi m/W$ shifts
the atlas by $m$ columns and rotates its offsets and log-covariances by $R_z^m$. We build the rotation videos of
Sec.~3.4 this way.
(ii)~\emph{Ties.} If Eq.~(2) has several optima, Step~2 still maps each optimum of the original object to an optimum of
the rotated object. The atlas built by the proposition is then still an optimal atlas of the rotated object, though
possibly not the one a solver returns. This does not affect the rotation videos, for which we never solve Eq.~(2) again.
(iii)~\emph{The center.} The slots sum to zero, $\sum_{ij}s_{ij}=0$, because the azimuths are evenly spaced and the polar
angles are symmetric about the equator. Expanding Eq.~(2) with $\|s_{ij}\|_2=r$ gives
$C(\gamma)=\sum_k\|\mu_k-o\|_2^2+Nr^2-2\sum_k\mu_k^\top s_{\gamma(k)}+2\,o^\top\sum_{ij}s_{ij}$, so the center only adds a
constant to the cost. The optimal assignment is therefore the same for every center, and another center adds the same
vector to every offset. Up to ties, the 99.97\% of visible Gaussians that move by exactly 8 columns in the rotation test of Sec.~3.2 thus do
not depend on the center.

\section{Additional qualitative results}
\label{sec:supp_qual}
\begin{figure}[t]\centering
\includegraphics[width=\linewidth]{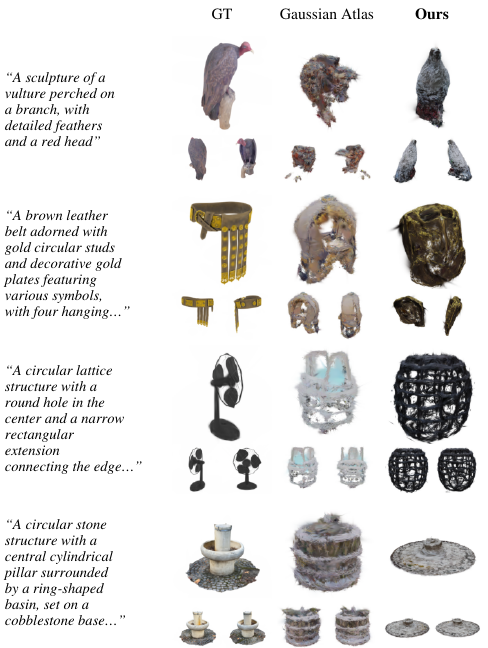}
\caption{\textbf{Four randomly drawn \gvset{} test objects with ground truth}, one large and two small views each.}
\label{fig:supp_gv}
\end{figure}

\paragraph{Random \gvset{} test objects} \Cref{fig:supp_gv} shows four of the 70 \gvset{} test objects, drawn at
random, with their ground truth. Our samples have the shape of the perched vulture but reduce the fountain to its flat
cobblestone base. They miss the belt, and the fan becomes the round lattice that its caption describes. \GA's samples
are fuzzy on all four objects.

\begin{figure*}[t]\centering
\includegraphics[width=0.49\textwidth]{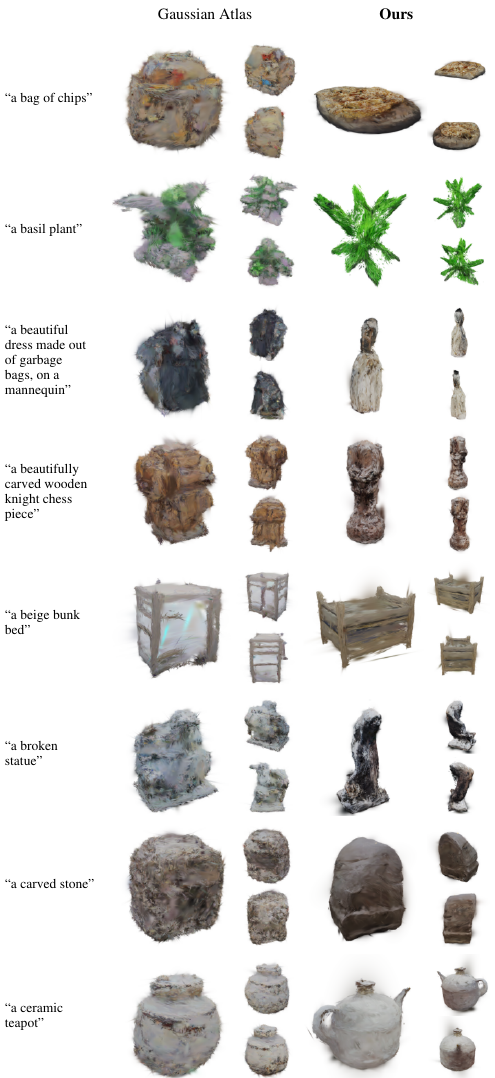}\hfill
\includegraphics[width=0.49\textwidth]{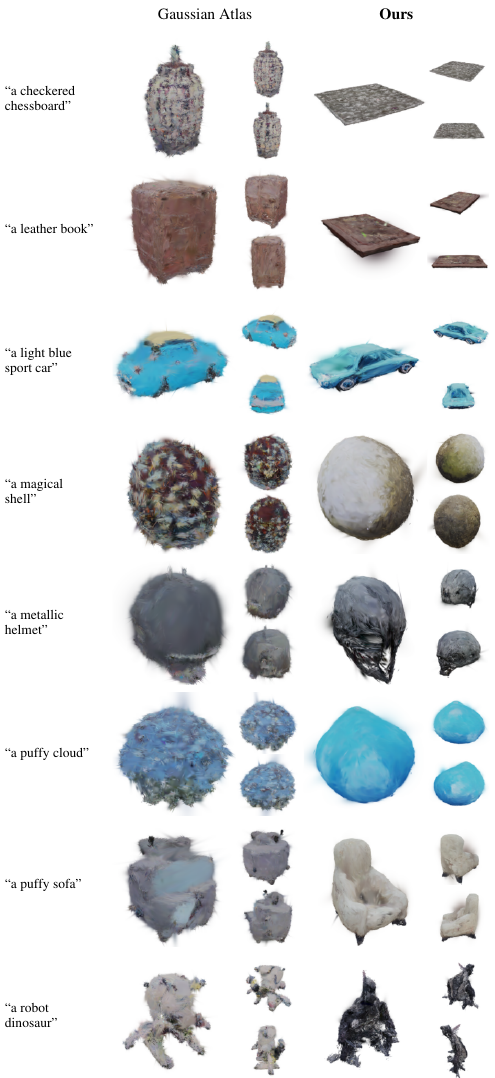}
\caption{\textbf{\GA{} and our model on the prompts showcased by \GA{} (prompts 1--16 in alphabetical order)}, one sample per prompt, no selection;
one large and two small views per object.}
\label{fig:supp_ga24}
\end{figure*}

\paragraph{The 24 prompts showcased by \GA{}} \Cref{fig:supp_ga24,fig:supp_ga24b} show \GA{} and our model on all 24
of these prompts, one sample per prompt without selection (Fig.~3\,(b) shows three of them). Many of our objects have the
parts the prompts ask for, such as the leaves of the basil plant and the spout and handle of the teapot, whereas most
of \GA's are fuzzy blobs of the right colors. Our model also fails on several prompts. It does not reproduce fine texture
patterns (the checkered chessboard and the striped shirt), transparent materials (the apple made of crystal) or counts
of repeated parts (the stack of delivery boxes), and it turns the magical shell into a ball, the dress made of
garbage bags into a plain white figure, the bunk bed into a single frame and the coffee cup with many holes into a cup
without holes. These prompts have no ground truth for FID and KID, so \cref{tab:ga24} reports
text alignment only. As on the test prompts (Tab.~2), our model is better than \GA{} on all three metrics.

\begin{table}[t]\centering\footnotesize\setlength{\tabcolsep}{4pt}
\caption{\textbf{Text alignment on the 24 prompts showcased by \GA{}} (no ground truth, so no FID).}
\label{tab:ga24}
\begin{tabular}{lccc}\toprule
Method & CLIP-L$\uparrow$ & CLIP-B$\uparrow$ & VQA$\uparrow$ \\\midrule
\GA{} & 18.53 & 24.19 & 0.407 \\
\oursthreeD{} & \textbf{20.57} & \textbf{25.87} & \textbf{0.501} \\
\bottomrule\end{tabular}\end{table}

\begin{figure*}[t]\centering
\includegraphics[width=\textwidth]{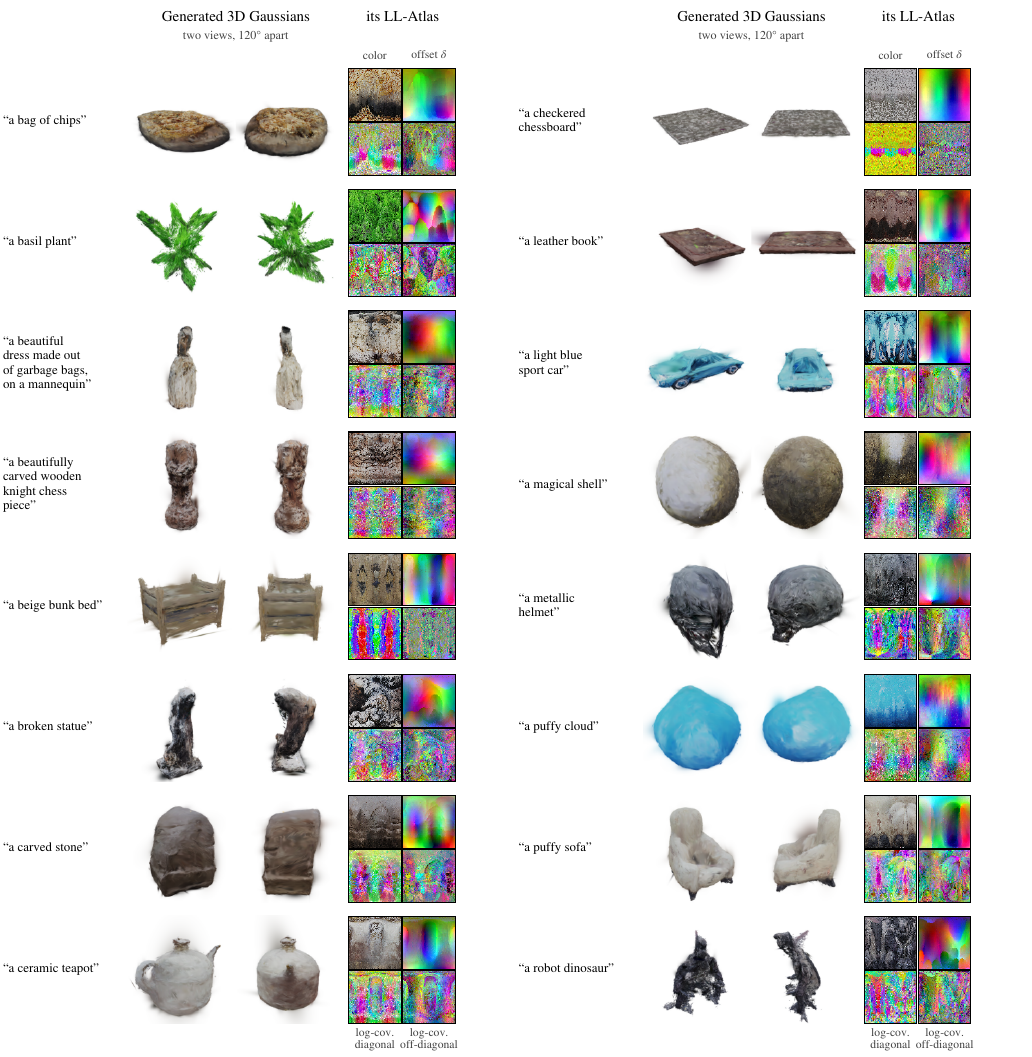}
\caption{\textbf{Our results on the prompts showcased by \GA{} with their \llatlas{}es (prompts 1--16 in alphabetical order).} Left: the generated 3D
Gaussians from two views. Right: the \llatlas{} the model generated for them, shown as color, offset
$\delta$, and the diagonal and off-diagonal entries of the log-covariance (each normalized for display;
opacity is close to 1 almost everywhere and omitted). Rows of the atlas are latitudes (top: north pole) and columns are
longitudes.}
\label{fig:supp_ga24_atlas_0}
\end{figure*}

\begin{figure*}[t]\centering
\includegraphics[width=0.49\textwidth]{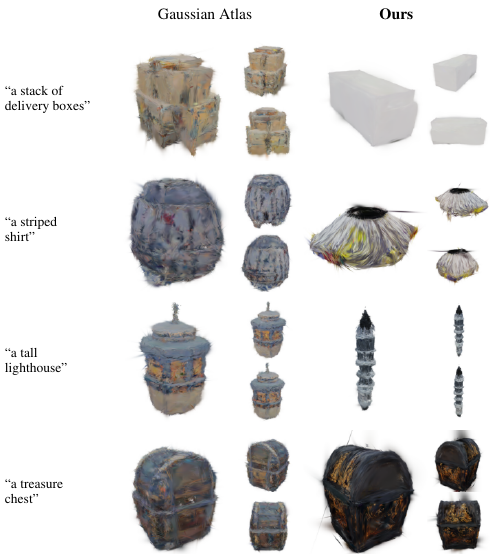}\hfill
\includegraphics[width=0.49\textwidth]{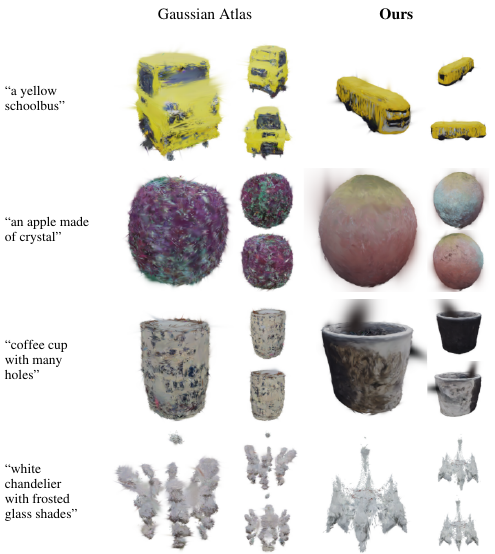}
\caption{\textbf{\GA{} and our model on the prompts showcased by \GA{} (prompts 17--24)}, as in \cref{fig:supp_ga24}.}
\label{fig:supp_ga24b}
\end{figure*}

\begin{figure*}[t]\centering
\includegraphics[width=\textwidth]{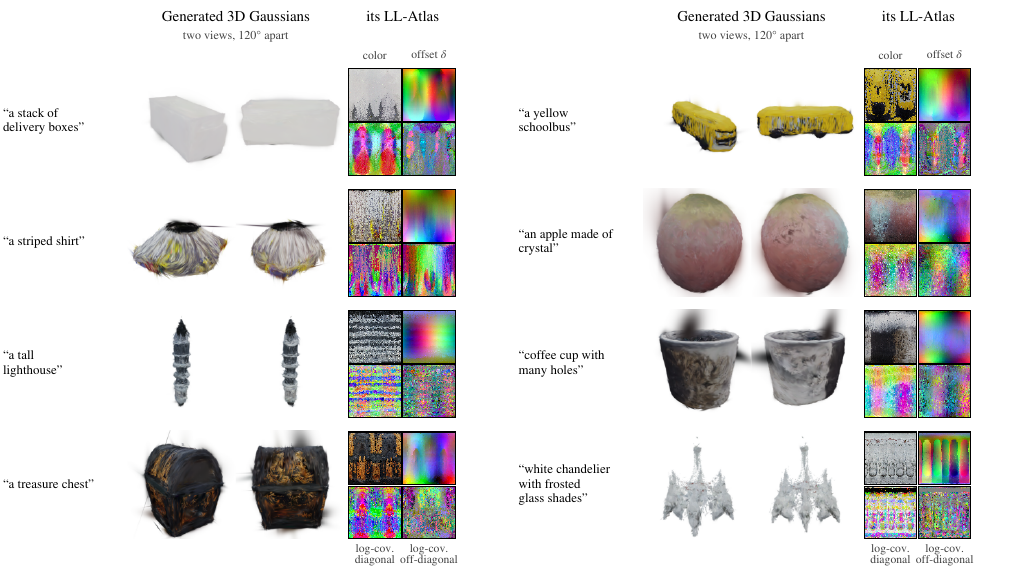}
\caption{\textbf{Our results on the prompts showcased by \GA{} with their \llatlas{}es (prompts 17--24)}, as in
\cref{fig:supp_ga24_atlas_0}.}
\label{fig:supp_ga24_atlas_1}
\end{figure*}

\paragraph{Generated atlases} \Cref{fig:supp_ga24_atlas_0,fig:supp_ga24_atlas_1} show our results on the same prompts
next to the \llatlas{} the model generated for each. In each atlas, the color channels show the surface of the object unwrapped by latitude and longitude. The offsets vary smoothly over large regions.


\end{document}